\documentclass[preprint,12pt,authoryear]{elsarticle}
\usepackage[T1]{fontenc}
\usepackage{amsmath,amssymb,bm}
\usepackage{graphicx}
\usepackage[table]{xcolor}
\usepackage{booktabs,colortbl,hhline,pict2e,array,multirow,tabularx}
\usepackage[hidelinks]{hyperref}
\hypersetup{pdfauthor={Jin Liu, Christian Alameda}}
\usepackage[capitalize,noabbrev]{cleveref}
\usepackage{caption}
\usepackage{placeins}
\definecolor{tabhead}{HTML}{D2E7DB}   
\definecolor{tabgroup}{HTML}{E7F2EC}  
\definecolor{tabzebra}{HTML}{F4F9F6}  
\definecolor{tabink}{HTML}{1F2937}
\definecolor{tabmute}{HTML}{6B7280}
\definecolor{tabno}{HTML}{B4BAC4}
\newcommand{\hd}[1]{\textbf{\boldmath\color{tabink}#1}}  
\newcommand{\tabdesign}{\setlength{\aboverulesep}{0pt}\setlength{\belowrulesep}{0pt}%
  \setlength{\heavyrulewidth}{0.9pt}\setlength{\lightrulewidth}{0.5pt}%
  \setlength{\extrarowheight}{1.2pt}\renewcommand{\arraystretch}{1.18}}

\newcommand{\NaleOut}{6\%}

\newcommand{\NaucBaseMaxPhiNN}{0.81}
\newcommand{\NaucBaseMaxPhiNine}{0.96}

\newcommand{\NaucBaseMinPhiNN}{0.73}
\newcommand{\NaucBaseMinPhiNine}{0.85}

\newcommand{\NaucPropPhiNN}{0.69}

\newcommand{\NcalBlockPhiNine}{0.69}

\newcommand{\Ncells}{18}

\newcommand{\NciDbE}{[\ensuremath{-}0.76, \ensuremath{-}0.53]}
\newcommand{\NciDbF}{[0.05, 0.18]}

\newcommand{\NciHsB}{[\ensuremath{-}0.06, \ensuremath{-}0.03]}

\newcommand{\NciSoB}{[0.03, 0.09]}

\newcommand{\NcorrTbot}{0.99}

\newcommand{\NcovBlockPhiNine}{51\%}

\newcommand{\NcstrSets}{90}

\newcommand{\NdistSelBaseOpen}{86\%}

\newcommand{\NdistSelPropOpen}{7\%}

\newcommand{\NdtPermAll}{80\%}

\newcommand{\NdtPropAll}{79\%}

\newcommand{\NfacSets}{405}
\newcommand{\NfdrAblFoldAll}{0.02}
\newcommand{\NfdrAblFoldPhiNN}{0.04}

\newcommand{\NfdrAblIidPhiNN}{0.40}

\newcommand{\NfdrAblRandPhiNN}{0.46}

\newcommand{\NfdrBaseMax}{0.55}

\newcommand{\NfdrBaseMin}{0.31}

\newcommand{\NfdrPropAll}{0.07}
\newcommand{\NfdrPropMax}{0.31}
\newcommand{\NfdrPropMaxCell}{$\phi=0.99$, $\rho=0.9$, $n=1000$}
\newcommand{\NfdrPropPhiNN}{0.16}

\newcommand{\NfpDrifterFbMaxPhiNine}{100\%}
\newcommand{\NfpDrifterFbMaxPhiZero}{17\%}

\newcommand{\NfpDrifterFbMinPhiNine}{94\%}

\newcommand{\NfpProxyFbMaxIidCorr}{100\%}

\newcommand{\NfpProxyFbMinIidCorr}{87\%}

\newcommand{\NfpProxyPropIidCorr}{3\%}

\newcommand{\NlagScanL}{30}

\newcommand{\NlagScanTray}{13}

\newcommand{\NnBaseAllDbCap}{Six}

\newcommand{\NnBaseAllSruCap}{Six}
\newcommand{\NnDeb}{2394}
\newcommand{\NnSru}{10081}

\newcommand{\NpdpOut}{21\%}
\newcommand{\NpowAblFoldAll}{0.41}
\newcommand{\NpowAblFoldPhiNN}{0.03}

\newcommand{\NpowPropAll}{0.54}
\newcommand{\NpowPropPhiNN}{0.15}
\newcommand{\NpowPropPhiNNNA}{0.14}
\newcommand{\NpowPropPhiNNNB}{0.16}
\newcommand{\NpowPropPhiNNRhoNineNA}{0.09}

\newcommand{\NpowPropPhiNineNA}{0.43}
\newcommand{\NpowPropPhiNineNB}{0.66}

\newcommand{\NpowPropPhiZero}{0.92}

\newcommand{\NrtwoBlockClosed}{0.75}
\newcommand{\NrtwoBlockNN}{0.26}

\newcommand{\NrtwoBlockOpen}{0.80}

\newcommand{\NrtwoBlockZero}{0.50}
\newcommand{\NrtwoDbBlock}{0.51}
\newcommand{\NrtwoDbShuf}{0.89}
\newcommand{\NrtwoHsBlock}{\ensuremath{-}0.29}
\newcommand{\NrtwoHsShuf}{0.64}

\newcommand{\NrtwoShufNN}{0.92}

\newcommand{\NrtwoShufZero}{0.49}
\newcommand{\NrtwoSoBlock}{0.29}
\newcommand{\NrtwoSoShuf}{0.71}
\newcommand{\NsePdpAll}{0.56}

\newcommand{\NsePropAll}{0.54}

\newcommand{\NseSingleAll}{0.71}

\newcommand{\NsecMed}{97}

\newcommand{\NsubSets}{60}

\newcommand{\NtcRatioClosed}{0.03}
\newcommand{\NtcRatioOpen}{0.91}
\newcommand{\NtcRatioSteps}{0.82}

\newcommand{\NtcSelOpen}{100\%}
\newcommand{\NtcSelSteps}{100\%}

\newcommand{\NzDbE}{4.1}
\newcommand{\NzDbF}{1.2}

\newcommand{\NzSoC}{8.2}

\newcommand{\NaaFdrDummyIid}{0.04}

\newcommand{\NaaFdrDummyMem}{0.69}

\newcommand{\NaaFdrMatchedNineIid}{0.07}

\newcommand{\NaaFdrMatchedProxyIid}{0.41}

\newcommand{\NaaFdrPropNineIid}{0.03}

\newcommand{\NaaFdrPropProxyIidLin}{0.43}
\newcommand{\NaaFdrPropProxyIidPeak}{0.03}

\newcommand{\NaaLEightFdr}{0.10}
\newcommand{\NaaLEightPow}{0.69}
\newcommand{\NaaLzCountFdr}{0.06}
\newcommand{\NaaLzCountPow}{0.74}
\newcommand{\NaaLzFracFdr}{0.61}
\newcommand{\NaaLzFracNsel}{8.3}

\newcommand{\NaaNNCells}{four}

\newcommand{\NaaNNPropBetter}{three}

\newcommand{\NaaPowPropNNIidPeak}{0.18}

\newcommand{\NaaReps}{30}

\newcommand{\NcellsOverNom}{seven}

\newcommand{\NcellsOverTen}{five}

\newcommand{\NdbInterMax}{1.2\%}
\newcommand{\NdbLFifteenSlope}{\ensuremath{-}0.84}

\newcommand{\NdbLThirtySlope}{\ensuremath{-}0.92}
\newcommand{\NdbLThirtyZ}{4.1}

\newcommand{\NfdrFixbMaxNN}{0.31}

\newcommand{\NfdrKoPhiNine}{0.50}
\newcommand{\NfdrKoPhiZero}{0.19}

\newcommand{\NfdrPermBlkAll}{0.07}
\newcommand{\NfdrPermBlkPhiNN}{0.03}

\newcommand{\NfdrPermBlkPhiZero}{0.15}
\newcommand{\NfdrPimpAll}{0.12}

\newcommand{\NpowPermBlkAll}{0.52}

\newcommand{\NpowPimpAll}{0.65}

\newcommand{\NrepAnyFalseBestLin}{20\%}
\newcommand{\NrepAnyFalseBestPeak}{27\%}

\newcommand{\NrepPaperLinLin}{0.926}
\newcommand{\NrepPaperLinPeak}{0.114}
\newcommand{\NrepPaperRfLin}{0.853}
\newcommand{\NrepPaperRfPeak}{0.382}

\newcommand{\NrepRtwoLinLin}{0.92}
\newcommand{\NrepRtwoLinPeak}{0.13}

\newcommand{\NrepRtwoRfLin}{0.84}
\newcommand{\NrepRtwoRfPeak}{0.43}

\newcommand{\NrepSeeds}{30}
\newcommand{\NshareFullCols}{90}
\newcommand{\NshareFullK}{29}
\newcommand{\NshareLzFullCols}{10}
\newcommand{\NshareLzFullK}{3}
\newcommand{\NshareLzRedCols}{9}
\newcommand{\NshareLzRedK}{2}
\newcommand{\NshareMaxDiff}{0.004}
\newcommand{\NshareRedCols}{81}
\newcommand{\NshareRedK}{26}
\newcommand{\NsruLagOneMax}{0.999}
\newcommand{\NsruLagOneMin}{0.994}
\newcommand{\NsubPerPhi}{20}

\newcommand{\E}{\mathbb{E}}
\newcommand{\one}{\bm 1}
\journal{Computers \& Chemical Engineering}
\makeatletter
\def\ps@pprintTitle{\let\@oddhead\@empty\let\@evenhead\@empty
  \def\@oddfoot{\footnotesize\itshape 2025\hfill}%
  \let\@evenfoot\@oddfoot}
\makeatother

\begin{document}
\begin{frontmatter}
\title{Interpretation of nonlinear relationships in process data using random forests}
\author{Jinxi Liu}
\author{Christian Alameda}
\address{The University of Sheffield, Sheffield, United Kingdom}

\begin{abstract}
Engineers read random forests fitted to plant data to learn which variables drive product quality.
Plant samples are autocorrelated and their inputs move together under feedback, so a forest that predicts well can still
report false relationships.
We found no procedure that controls these false relationships in process data or shows when forest explanations deserve
trust.
This paper sets out to make forest explanations of process data report the relationships that the evidence supports
while keeping false discoveries rare.
We test each variable by refitting forests on distant time blocks under an autocorrelation-robust test, and we draw its
sustained effect mostly inside the operating envelope.
Averaged over the \Ncells{} design cells of \NfacSets{} simulations, the false-discovery rate was \NfdrPropAll{} at a nominal
0.05, against \NfdrBaseMin{} to \NfdrBaseMax{} for seven standard methods, but highly persistent records raised it, most
when they were short and the inputs correlated, and cut power.
Plant data and a simulated reactor showed that shuffled splits overstate accuracy and that feedback hides plant effects,
so trustworthy explanation needs time-aware evaluation and excitation.

\end{abstract}

\begin{keyword}
Random forest \sep Interpretable machine learning \sep Variable importance \sep Accumulated local effects \sep
Autocorrelation \sep Closed-loop data \sep Soft sensor
\end{keyword}
\end{frontmatter}

\section{Introduction}\label{sec:intro}

Engineers learn from plant historians how operating conditions shape product quality. Machine learning
turns these records into soft sensors \citep{kadlec2009}. Random forests are a common choice, because they fit
nonlinear relationships with little tuning \citep{breiman2001}. Engineers then read the fitted forest through importance
scores and effect plots \citep{auret2012}. These readings decide which tags enter a soft sensor and which set point an
operator should move \citep{fortuna2007}. An explanation that reports a false relationship therefore misleads both decisions.

Forest explanations come from a few standard tools, and their weakness under correlated inputs is well documented.
Importance measures rank the inputs by the loss after an input is shuffled \citep{breiman2001} or by Shapley values
\citep{lundberg2020}. Effect plots show how the prediction changes with one input \citep{friedman2001,apley2020}. When
inputs are correlated, shuffling and partial dependence query the forest at combinations that never occur
\citep{strobl2008,hooker2021}.
Conditional permutation and refitting reduce this extrapolation \citep{strobl2008,lei2018,molnar2023}. Permutation $p$
values and knockoffs attach false-discovery control to importance scores \citep{altmann2010,candes2018}, and formal tests also exist for random forests \citep{mentch2016}. These remedies, however, assume that the samples are independent.

Process data break this assumption, because consecutive samples share slow disturbances. Fouling and catalyst decay
drift over hours or weeks. Plants also move between operating modes through transitions, so the statistics of the
records change over time \citep{wang2015}. Two unrelated series that both drift can look strongly related \citep{granger1974}. With a
shuffled split, every test sample has training neighbours a few samples away, so accuracy is overstated
\citep{roberts2017}. 

Process inputs are also correlated and delayed, and controllers often move them. Common disturbances and control moves make
many tags change together \citep{kadlec2009}. Transport and analysis delays spread the effect of one variable over several
lagged inputs \citep{fortuna2005}. Feedback goes further, because a controller that moves an input to cancel disturbances
removes the variation through which the input acts. Plant behaviour is then identifiable only from variation that the
feedback did not create \citep{forssell1999}. Process studies of forest interpretation
have not yet faced these properties together.

The closest process studies showed that forest explanations can work, but on data unlike plant records.
\citet{auret2012} brought out-of-bag permutation importance and partial dependence plots to mineral processing data. A
random dummy input supplied the importance threshold. On two simulated systems with additive noise the forest found the
influential variables. On a correlated calcium carbide furnace data set, however, the dummy threshold flagged every variable.
\citet{aldrich2020}
refitted forests on coalitions of correlated plant variables and divided the explained variance by Shapley values. Neither
study discussed autocorrelation or dead times, and neither discussed feedback. Whether their
conclusions hold for plant records is therefore open.

This paper proposes a procedure in three steps that is built around these properties. The fit step scores every sample with a forest trained
on distant time blocks. The test step refits the forest without each variable and selects variables with an
autocorrelation-robust test at a target false-discovery rate. The draw step moves all lags of a variable together and
keeps most queries inside the operating envelope. The procedure checks for feedback and states when
the data cannot reveal a plant effect. Its contribution is one procedure that pairs a predictive target with a test built
for autocorrelated process data. Section~\ref{sec:method} presents the procedure and Section~\ref{sec:design} the benchmarks.
Section~\ref{sec:results} reports the results, and Sections~\ref{sec:discussion} and~\ref{sec:conclusions} discuss them
and conclude.

\section{Process-aware interpretation}\label{sec:method}

\subsection{Setting and targets}\label{sec:targets}
Let $\bm x_t$ collect the $p$ measured tags and $y_t$ the quality variable at sample $t$. Effects act with delays, so the
forest uses the lag window $\bm z_t=(\bm x_t^\top,\dots,\bm x_{t-L}^\top)^\top$, and variable $j$ is the group $G_j$ of its
$L+1$ lagged copies. The first target is the relevance
\begin{equation}
\Delta_j=\E\big[(y_t-m_{-j}(\bm z_t^{-j}))^2\big]-\E\big[(y_t-m(\bm z_t))^2\big],
\label{eq:delta}
\end{equation}
where $m$ and $m_{-j}$ are the regression functions of $y_t$ on the window with and without $G_j$. $\Delta_j$ is zero only
when $y_t$ is conditionally mean independent of the variable given all other tags, so a proxy of a measured driver is
irrelevant \citep{williamson2021}. The second target is the sustained effect $g_j$, the accumulated local effect
\citep{apley2020} of moving all lags of variable $j$ together inside the visited operating envelope. Both targets are
predictive and match causal effects only when the variables move independently of the feedback.

\begin{figure}[!tbp]
\centering
\includegraphics[width=\textwidth]{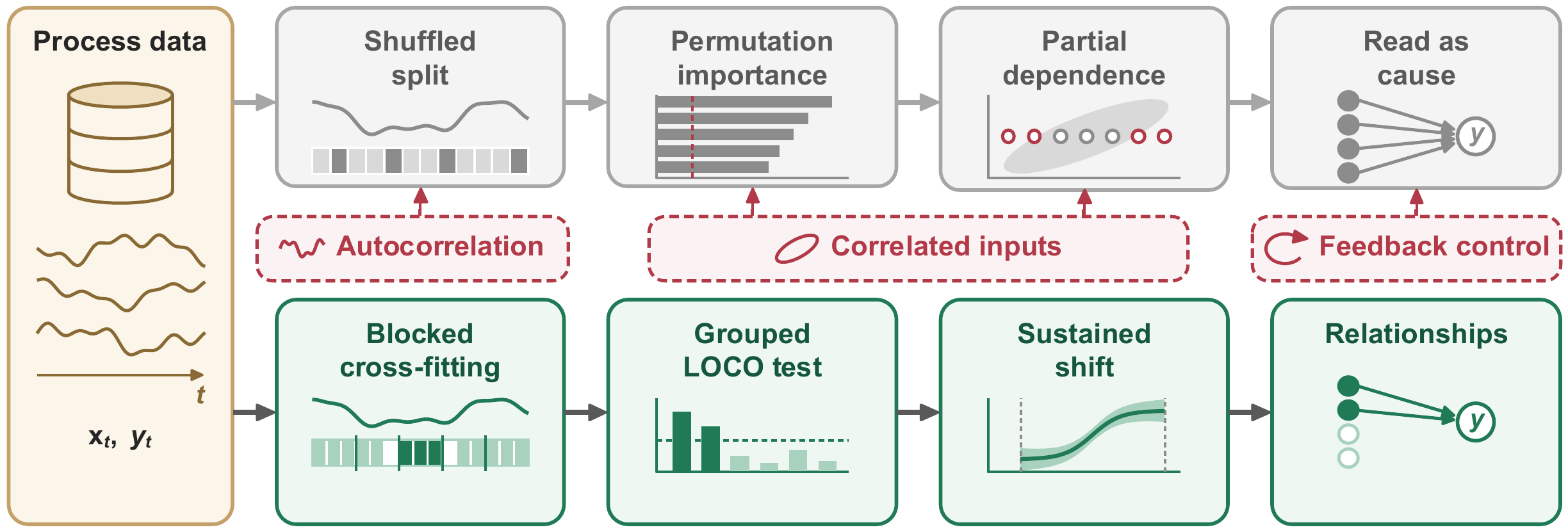}
\caption{Process-aware interpretation of random forests.}
\label{fig:overview}
\end{figure}

\subsection{Fit, test and draw}\label{sec:procedure}
\textit{Fit.} The rows are split into $K=5$ contiguous blocks (\cref{fig:overview}). The forest $\hat f_{-k}$ for block $B_k$ is trained on the
other blocks, leaving a guard gap of $g=L+\tau_e$ rows on each side, capped at $n/(2K)$ \citep{racine2000,roberts2017}. Here $\tau_e$
is the lag at which the autocorrelation of $y$ falls below $1/e$. Every row is thus predicted by a forest that neither it
nor its neighbours trained, which gives a blocked $R^2$ free of time leakage.

\textit{Test.} For each group $G_j$, the fold forests are refitted without the group on the same rows and seeds, a grouped
version of leave-one-covariate-out (LOCO) inference \citep{lei2018}. The per-row loss differences
\begin{equation}
d_{j,t}=\big(y_t-\hat f^{(-j)}_{-k}(\bm z^{-j}_t)\big)^2-\big(y_t-\hat f_{-k}(\bm z_t)\big)^2,\qquad t\in B_k,
\label{eq:dt}
\end{equation}
estimate $\Delta_j$ through their mean $\bar d_j$. Because they are autocorrelated, $z_j=\bar d_j/\hat\sigma_{\mathrm{HAC}}
(\bar d_j)$ uses a Newey--West long-run variance \citep{newey1987} with the plug-in bandwidth of \citet{andrews1991}. The Benjamini--Hochberg rule at $q=0.05$ then selects the set $\hat S$ of variables from the one-sided $p$ values
\citep{benjamini1995}. Refitting avoids the extrapolation of shuffling \citep{lei2018,hooker2021}.

\textit{Draw.} The lag with the largest single-lag accumulated local effect estimates the dead time $\hat d_j$. Let
$\one_j$ add one unit to every lag of variable $j$, so that $\bm z_t+\delta\one_j$ shifts them all by $\delta$. The sustained effect bins the rows by quantiles $u_0<\dots<u_M$ of
$x_{j,t-\hat d_j}$ and moves the whole lag window of a row in bin $b$ to the bin edges $u_{b-1}$ and $u_b$,
\begin{equation}
\hat\ell_{j,t}=\hat f_{-k}\big(\bm z_t+(u_b-x_{j,t-\hat d_j})\one_j\big)-\hat f_{-k}\big(\bm z_t+(u_{b-1}-x_{j,t-\hat d_j})\one_j\big).
\label{eq:ale}
\end{equation}
Averaging within $M=20$ bins, accumulating and centring gives the curve $\hat g_j$. A second-order version on an $8\times8$ grid, with its first-order parts removed, measures interactions.
A moving-block bootstrap \citep{kunsch1989} with blocks of $\max(L+1,\tau_e)$ rows gives bands and slope intervals,
which describe stability rather than coverage (\cref{sec:res-select}).

Apart from the dummy rules of the \citet{auret2012} benchmark, all forest-based methods share one forest: 200 trees,
0.33 of the features per split (rounded down), at least five rows per leaf and half of the rows per tree. A refit without one tag draws the same share of fewer columns (\NshareRedK{} of \NshareRedCols{}
against \NshareFullK{} of \NshareFullCols{} at $L=8$, and within \NshareMaxDiff{} in every design with $L\ge8$); with few
columns the count must be held fixed instead (\cref{sec:res-aa}). The test needs $(p+1)K$ fits, a median of
\NsecMed{}~s per synthetic run of 2500 rows, baselines included, on one desktop core.

\section{Benchmarks and protocol}\label{sec:design}

\textit{Synthetic process networks.} Inputs $x_1$ to $x_4$ act on the output through a saturation $1.5\tanh(1.5v)$, an
optimum $-0.8v^2$, a threshold $1.5\max(0,v-0.3)$ and an exponential $0.6e^{0.7v}$, with dead times of 2, 6, 0 and 4
samples ($v$ is the delayed input), plus an interaction $0.6v_1v_2$. Two proxies share a common factor with them but do not act on the output, and two
drifting and two independent tags are irrelevant. Inputs are unit-variance AR(1) processes with coefficient $\phi$ that load $\sqrt\rho$ on a common factor, and the output adds an AR(1) disturbance with half the signal
variance. Crossing $\phi\in\{0,0.9,0.99\}$, $\rho\in\{0,0.6,0.9\}$ and $n\in\{1000,2500\}$ gave \NfacSets{} data sets, analysed
with $L=8$. A separate set of \NsubSets{} data sets ($\rho=0.6$, $n=2500$, \NsubPerPhi{} per $\phi$) evaluates interactions and
bootstrap bands.

\textit{Reactor.} An exothermic first-order reaction in a cooled tank \citep{uppal1974} was simulated with $V=100$~L,
$k_0=7.2\times10^{10}$~min$^{-1}$, $E/R=8750$~K, $\Delta H=-10^4$~J~mol$^{-1}$, $\rho c_p=239$~J~L$^{-1}$~K$^{-1}$ and
$UA=5\times10^4$~J~min$^{-1}$~K$^{-1}$. Four inputs vary slowly, the catalyst activity drifts unmeasured, an analyser adds
a dead time of 1.5~min, and two irrelevant tags are added. Three modes were simulated (\NcstrSets{} data sets): open loop, a
proportional--integral loop that holds the temperature at 350~K through the coolant, and that loop with random set-point
steps. The truth is the open-loop steady-state map, and all methods use $L=12$.

\textit{Industrial data.} The debutanizer data contain \NnDeb{} samples of seven inputs and the butane content of the
bottom product, measured by an analyser downstream of the column \citep{fortuna2005}; the two bottom-temperature sensors
correlate at \NcorrTbot{} and form one group. The sulfur recovery unit (SRU) data contain \NnSru{} one-minute samples of
five gas and air flows and the H$_2$S and SO$_2$ contents of the tail gas \citep{fortuna2003}. Operators set the first MEA
air flow, while a loop on the tail-gas analysers moves the second \citep{fortuna2007}. Both use $L=15$.

\textit{The benchmark of \citet{auret2012} under process conditions (post hoc).} We reproduced their two simulated
systems with $n=500$: $10x_1+5x_2+2.5x_3$ plus unit noise with ten inputs on $[0,1]$, and $\mathrm{peaks}(x_1,x_2)+
2\sin(\pi x_3)$ plus noise of standard deviation 0.2 with ten inputs on $[-3,3]$. We gave every input AR(1) memory with
$\phi\in\{0.9,0.99\}$, keeping the uniform marginals, with independent or equally persistent noise, and in two conditions
replaced $x_4$ and $x_5$ by proxies of $x_1$ and $x_2$ (correlation 0.95). Three rules were compared on \NaaReps{}
replicates per condition. Their rule selects a variable whose 30 unscaled out-of-bag permutation importances (30 forests of 500
trees) all exceed the 95th percentile of a standard-normal dummy's, the most favourable reading in our reproduction. The matched rule, which we added to give their dummy a fair chance under memory, redraws an AR(1) dummy with the inputs' median lag-one
autocorrelation for every forest. The third is the proposed test with the synthetic-benchmark settings, including $L=8$,
since an analyst does not know that the systems are static.

\textit{Baselines, metrics and protocol.} Seven baselines represent standard practice on a shuffled 70/30 split. Impurity
importance and TreeSHAP select a tag that beats every shadow copy \citep{kursa2010,lundberg2020}; test-set and
conditional-subgroup permutation, a loss increase above twice its standard deviation \citep{breiman2001,molnar2023};
out-of-bag permutation, a standardised importance above 1.96; PLS, a variable importance in projection above one; and the
lasso, a non-zero coefficient. Three post hoc baselines used the same data sets: permutation $p$ values from 50 response
permutations with the Benjamini--Hochberg rule \citep[PIMP;][]{altmann2010}, group model-X knockoffs with forest
importance \citep{candes2018,dai2016}, and test-set permutation on the time blocks of the proposed test. Effects are
compared with partial dependence \citep{friedman2001}, SHAP dependence \citep{lundberg2020} and single-lag effects. The metrics are the false-discovery rate and
power of selection, the AUC of importance scores, the shape error relative to the spread of the true curve, and dead times
recovered within one sample. We froze the protocol, its hypotheses and the seeds before any evaluation, and will release the
protocol and the outcome of each hypothesis with the code. Two logged deviations touched no existing result: fewer replicates for $n=2500$, because the shared computer was
heavily loaded, and a leak-free interaction statistic \citep{apley2020}. The debutanizer runs at $L=\NlagScanL{}$,
the fixed-$b$ reference and the static runs at $L=0$ are also post hoc.

\section{Results}\label{sec:results}

\subsection{Standard explanations on process data}\label{sec:res-traps}
Autocorrelation inflated held-out accuracy: the shuffled and blocked $R^2$ agreed without it (\NrtwoShufZero{} and
\NrtwoBlockZero{}), but at $\phi=0.99$ the shuffled split reported \NrtwoShufNN{} against a blocked \NrtwoBlockNN{}. The
same leak made irrelevant tags look like drivers: at $\phi=0.9$ the five forest-based baselines selected the drifting
tags in \NfpDrifterFbMinPhiNine{} to \NfpDrifterFbMaxPhiNine{} of the replicates, against at most
\NfpDrifterFbMaxPhiZero{} without autocorrelation. Correlation alone caused a second error: with independent samples and
correlated inputs, the same rules selected the proxies in \NfpProxyFbMinIidCorr{} to \NfpProxyFbMaxIidCorr{} of the
replicates, against \NfpProxyPropIidCorr{} for the proposed test. For two inputs with $\rho=0.9$, \NpdpOut{} of the partial-dependence queries fell outside the
99\% ellipse of the data, against \NaleOut{} of the shifts of \cref{eq:ale}.

\subsection{Selection and effects in the factorial design}\label{sec:res-select}
\begin{figure}[!tbp]
\centering
\includegraphics[width=\textwidth]{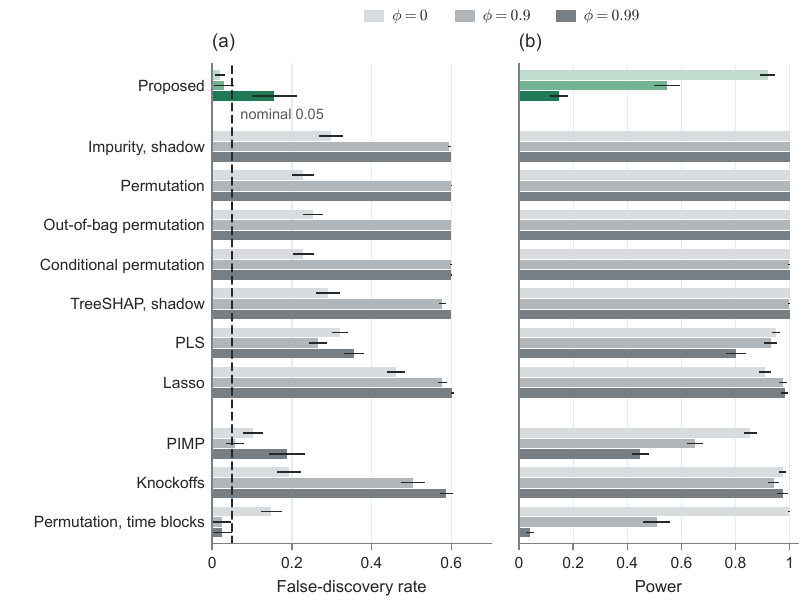}
\caption{False discoveries and power in the factorial design. Means with 95\% intervals; last three rows: post hoc baselines.}
\label{fig:selection}
\end{figure}

\begin{figure}[!tbp]
\centering
\includegraphics[width=\textwidth]{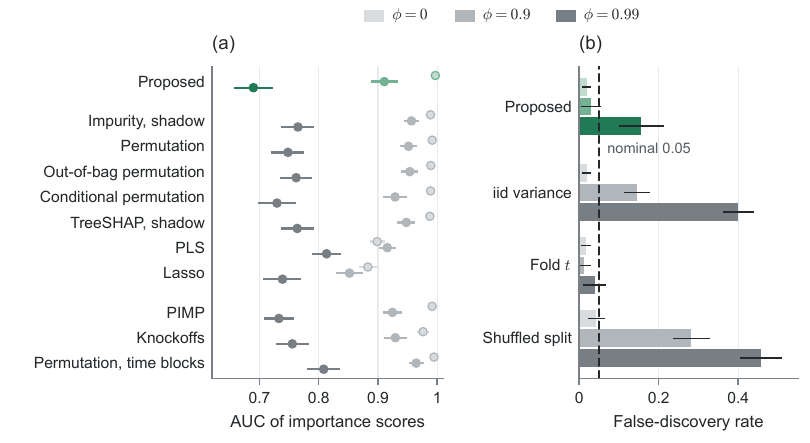}
\caption{Ranking and ablations in the factorial design. Means with 95\% intervals.}
\label{fig:ranking}
\end{figure}

Averaged over the \Ncells{} cells, the test's false-discovery rate was \NfdrPropAll{} at a nominal 0.05, against
\NfdrBaseMin{} to \NfdrBaseMax{} for the seven baselines (\cref{fig:selection}a). It exceeded 0.05 in \NcellsOverNom{}
cells and 0.10 in \NcellsOverTen{}, short of the registered 16 cells at or below 0.10, and peaked at \NfdrPropMax{} for
\NfdrPropMaxCell{}, where the test found \NpowPropPhiNNRhoNineNA{} of the relevant variables. The baselines ranked well
at $\phi=0.9$ (AUC \NaucBaseMinPhiNine{} to \NaucBaseMaxPhiNine{}; \cref{fig:ranking}a) but six of the seven selected almost
every tag; at $\phi=0.99$ the test
ranked worst (\NaucPropPhiNN{}, against \NaucBaseMinPhiNN{} to \NaucBaseMaxPhiNN{}). Of the post hoc baselines, knockoffs exceeded the
nominal rate even without autocorrelation (\NfdrKoPhiZero{}) and further once samples had memory (\NfdrKoPhiNine{} at
$\phi=0.9$), and knockoff+ never selected, since ten tags cannot reach the
$1/q$ selections it needs. PIMP found more relevant variables (\NpowPimpAll{}) at a higher rate
(\NfdrPimpAll{}), from proxies and from drifts at $\phi=0.99$. Permutation on the same time blocks came close (\NfdrPermBlkAll{},
power \NpowPermBlkAll{}), safer at $\phi=0.99$ (\NfdrPermBlkPhiNN{}) but keeping proxies without autocorrelation
(\NfdrPermBlkPhiZero{}).
Fewer false discoveries cost power (\cref{fig:selection}b): the test found \NpowPropPhiZero{} of the relevant variables without
autocorrelation, \NpowPropPhiNineNA{} to \NpowPropPhiNineNB{} at $\phi=0.9$ and \NpowPropPhiNNNA{} to \NpowPropPhiNNNB{}
at $\phi=0.99$.

Each design choice mattered (\cref{fig:ranking}b). At $\phi=0.99$ an iid variance raised the rate from \NfdrPropPhiNN{}
to \NfdrAblIidPhiNN{}, and a shuffled split raised it to \NfdrAblRandPhiNN{}. A $t$ test on the five fold means (fold $t$)
kept it at \NfdrAblFoldAll{} overall and \NfdrAblFoldPhiNN{} at $\phi=0.99$, but found \NpowAblFoldAll{} and
\NpowAblFoldPhiNN{} of the relevant variables, against \NpowPropAll{} and \NpowPropPhiNN{}. Part of the test's power in
persistent records thus rests on $p$ values that are too small. A fixed-$b$ reference \citep{kiefer2005} left the worst cell at \NfdrFixbMaxNN{}; as irrelevant tags had negative mean
loss differences on average, the excess comes from occasional long drifts, with no sign of a systematic leak.

Sustained shifts recovered lagged nonlinear effects better than single-lag plots (shape errors \NsePropAll{} and
\NseSingleAll{}) but barely better than partial dependence (\NsePdpAll{}), and they located the dead time within one
sample as often as single-lag permutation importance (\NdtPropAll{} and \NdtPermAll{}). The draw step thus gains by querying fewer points off the envelope and by grouping lags; its accuracy is close to that of
partial dependence. Block-bootstrap bands reached \NcalBlockPhiNine{} of the
spread across replicates at $\phi=0.9$ but covered only \NcovBlockPhiNine{} of the true curve, so they measure
stability.

\subsection{The benchmark of Auret and Aldrich under process conditions}\label{sec:res-aa}
Our reproduction matched their two systems with independent samples: over \NrepSeeds{} data sets, linear regression and
the forest reached $R^2$ values of \NrepRtwoLinLin{} and \NrepRtwoRfLin{} on the linear system (published
\NrepPaperLinLin{} and \NrepPaperRfLin{}) and \NrepRtwoLinPeak{} and \NrepRtwoRfPeak{} on the peaks system
(\NrepPaperLinPeak{} and \NrepPaperRfPeak{}). The forest flagged $x_1$ to $x_3$ in every data set and partial dependence
recovered the published shapes, yet even in its most favourable reading the dummy rule flagged a noise input in
\NrepAnyFalseBestLin{} and \NrepAnyFalseBestPeak{} of the data sets.

Memory in the inputs broke the dummy rule (\cref{tab:aa}, a new set of \NaaReps{} replicates per condition). With $\phi=0.9$ or more it flagged nearly every input, and its
mean false-discovery rate rose from \NaaFdrDummyIid{} to \NaaFdrDummyMem{}. The matched dummy removed most of these errors at $\phi=0.9$ (\NaaFdrMatchedNineIid{} with independent noise) and kept more power than the
proposed test, whose rate was \NaaFdrPropNineIid{}. At $\phi=0.99$ both erred more. The test kept fewer false discoveries
in \NaaNNPropBetter{} of the \NaaNNCells{} cells but found only \NaaPowPropNNIidPeak{} of the peaks inputs. Neither dummy rule rejected proxies, which kept the matched rule's rate near \NaaFdrMatchedProxyIid{} even without
memory. The test rejected the proxies
of the peaks system (\NaaFdrPropProxyIidPeak{}) but not those of the linear system (\NaaFdrPropProxyIidLin{}), where a proxy
helped the forest approximate its strong linear driver.

The test also depends on the number of candidate features per split. At $L=0$ a refit without one input drew
\NshareLzRedK{} of \NshareLzRedCols{} columns per split instead of \NshareLzFullK{} of \NshareLzFullCols{}, so every
refit lost accuracy and the test selected \NaaLzFracNsel{} of ten inputs on average (rate \NaaLzFracFdr{}). Holding the
count at \NshareLzFullK{} removed this artefact (rate \NaaLzCountFdr{}, power \NaaLzCountPow{}, against
\NaaLEightFdr{} and \NaaLEightPow{} at $L=8$).

\begin{table}[!tbp]
\centering\scriptsize\tabdesign\setlength{\tabcolsep}{3pt}
\caption{Benchmark of \citet{auret2012} under process conditions (post hoc). Means over \NaaReps{} replicates; cells: linear / peaks system.}
\label{tab:aa}
\begin{tabular}{l*{6}{c}}
\toprule
\rowcolor{tabhead} & \multicolumn{3}{c}{\hd{False-discovery rate}} & \multicolumn{3}{c}{\hd{Power}}\\
\rowcolor{tabhead}\hd{Input memory $\phi$} & \hd{Dummy} & \hd{Matched} & \hd{Proposed} & \hd{Dummy} & \hd{Matched} & \hd{Proposed}\\
\midrule
0 (as published) & 0.02 / 0.07 & 0.00 / 0.02 & 0.03 / 0.00 & 1.00 / 1.00 & 1.00 / 1.00 & 0.91 / 0.93 \\
\rowcolor{tabzebra}0.9 & 0.70 / 0.66 & 0.08 / 0.05 & 0.02 / 0.03 & 1.00 / 1.00 & 0.94 / 1.00 & 0.84 / 0.79 \\
0.9, AR noise & 0.70 / 0.67 & 0.14 / 0.03 & 0.03 / 0.03 & 1.00 / 1.00 & 0.96 / 1.00 & 0.77 / 0.79 \\
\rowcolor{tabzebra}0.99 & 0.70 / 0.70 & 0.28 / 0.10 & 0.17 / 0.07 & 1.00 / 1.00 & 0.64 / 0.88 & 0.52 / 0.18 \\
0.99, AR noise & 0.70 / 0.70 & 0.30 / 0.14 & 0.15 / 0.19 & 1.00 / 1.00 & 0.61 / 0.81 & 0.40 / 0.18 \\
\rowcolor{tabzebra}0, proxy & 0.42 / 0.42 & 0.40 / 0.41 & 0.43 / 0.03 & 1.00 / 1.00 & 1.00 / 1.00 & 0.98 / 0.94 \\
0.9, AR noise, proxy & 0.70 / 0.67 & 0.44 / 0.41 & 0.19 / 0.04 & 1.00 / 1.00 & 1.00 / 1.00 & 0.74 / 0.71 \\
\bottomrule
\end{tabular}
\end{table}

\subsection{Industrial data}\label{sec:res-real}
\begin{figure}[!tbp]
\centering
\includegraphics[width=\textwidth]{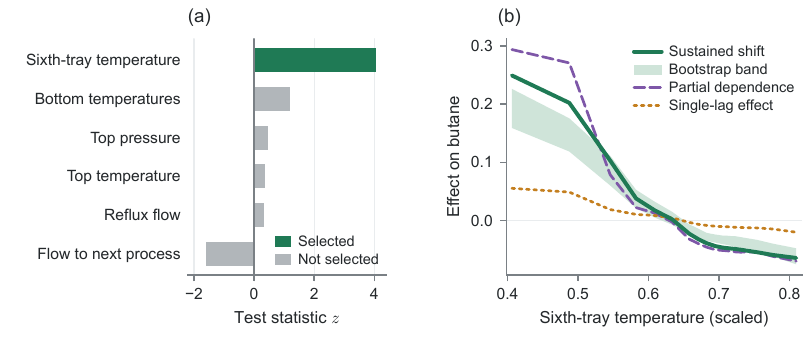}
\caption{Debutanizer column: test statistics and effect of the sixth-tray temperature.}
\label{fig:debutanizer}
\end{figure}

\begin{figure}[!tbp]
\centering
\includegraphics[width=\textwidth]{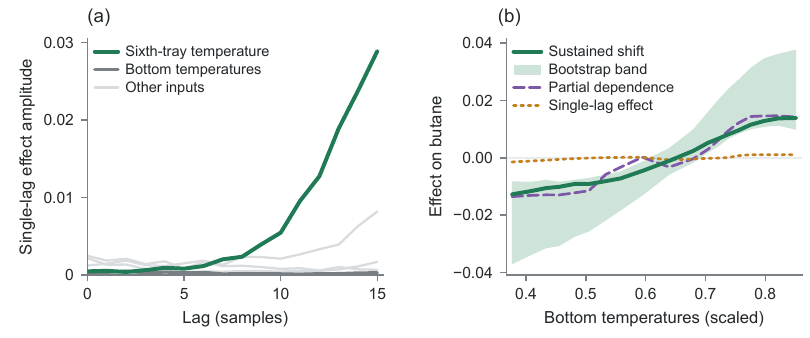}
\caption{Debutanizer column: lag profiles and effect of the bottom temperatures.}
\label{fig:deblags}
\end{figure}

On the debutanizer the shuffled split reported an $R^2$ of \NrtwoDbShuf{}
against a blocked \NrtwoDbBlock{}, and \MakeLowercase{\NnBaseAllDbCap{}} of the seven baselines selected all six variable
groups (PLS selected three). The test selected only the sixth-tray temperature ($z=\NzDbE{}$; \cref{fig:debutanizer}a), whose sustained effect fell steeply
(block-bootstrap slope interval \NciDbE{}; \cref{fig:debutanizer}b), as a hotter tray sends more butane overhead. The bootstrap refits one forest per resample without cross-fitting, which gave a
flatter curve here, so the estimate (slope \NdbLFifteenSlope{}) lies outside the band at 12 of its 19 grid points. Its lag profile still rose at the
edge of the registered window (\cref{fig:deblags}a), because the last lag of a short window absorbs longer lags; at
$L=\NlagScanL{}$ (post hoc) it peaked at lag \NlagScanTray{}, consistent with the downstream analyser, and the test again
selected only this tag ($z=\NdbLThirtyZ{}$, slope \NdbLThirtySlope{} against \NdbLFifteenSlope{}). The registered expectation of a falling effect of the bottom temperatures failed.
Their weakly positive slope (\NciDbF{}; \cref{fig:deblags}b) is no evidence of the opposite, because the group was not selected ($z=\NzDbF{}$). The three strongest interactions involved the tray temperature and carried at most
\NdbInterMax{} of the prediction variance.

The SRU shows what the test reports when time blocks disagree. Shuffled splits suggested $R^2$ values of \NrtwoHsShuf{}
for H$_2$S and \NrtwoSoShuf{} for SO$_2$, but across blocks the forest reached only \NrtwoHsBlock{} and \NrtwoSoBlock{}.
The test selected no flow for H$_2$S and only the feedback-controlled air flow for SO$_2$ ($z=\NzSoC{}$), whereas
\MakeLowercase{\NnBaseAllSruCap{}} baselines selected all five flows. The unselected operator-set air flow had
stoichiometric slopes (H$_2$S \NciHsB{}, SO$_2$ \NciSoB{}), consistent with the chemistry but not evidence of an effect. Three registered SRU expectations failed, on the gas-flow slope for SO$_2$, the selection of
the controlled flow for H$_2$S and the strongest H$_2$S interaction.

\subsection{Feedback in the simulated reactor}\label{sec:res-cstr}
\begin{figure}[!tbp]
\centering
\includegraphics[width=\textwidth]{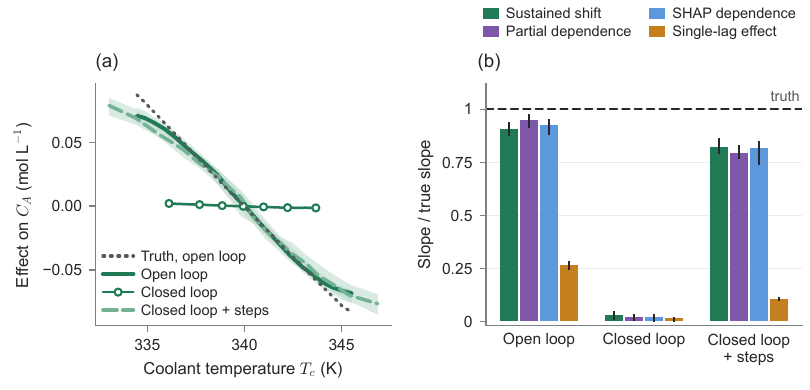}
\caption{Coolant effect under feedback control. Medians with interquartile ranges.}
\label{fig:cstr}
\end{figure}

Feedback changed what the forest could learn about the coolant (\cref{fig:cstr}). In open loop the test selected the
coolant in \NtcSelOpen{} of the replicates, with a median slope of \NtcRatioOpen{} times the truth (\cref{fig:cstr}b), and selected either
irrelevant tag in only \NdistSelPropOpen{} of them, against \NdistSelBaseOpen{} for the baselines. Under tight temperature
control the forest still predicted well (blocked $R^2$ \NrtwoBlockClosed{}, against \NrtwoBlockOpen{} in open loop), but its coolant slope shrank
to at most \NtcRatioClosed{} of the true slope in every effect method, and the test never selected the coolant. Random set-point steps restored the slope to \NtcRatioSteps{} of the truth and the selection rate to
\NtcSelSteps{}.

\section{Discussion}\label{sec:discussion}

In our benchmarks, how a forest was evaluated mattered more than which importance measure was read. The baselines ranked the
relevant variables well, yet six of the seven selected most irrelevant tags once the samples were autocorrelated. A variable that the test
does not select should be read as ``not shown'' rather than ``irrelevant''.

These results qualify the conclusions of \citet{auret2012} rather than overturn them. With independent samples our
reproduction confirmed their accuracy, rankings and effect shapes, but their threshold needs a dummy that behaves like the
noise inputs. A dummy with matched memory repaired most errors at moderate autocorrelation, yet no dummy can reject
proxies, which carry real but redundant information, as their own calcium carbide furnace data showed. Refitting rejected proxies except in
the strong linear system, so a selected variable is relevant to the fitted forest, and a plant driver only when the
forest approximates the plant well.

In practice, accuracy should be reported on time blocks with a guard gap, and redundant sensors should be tested as one
group. Explanations of closed-loop data describe the operated plant, and they become causal only with set-point steps,
dither or plant tests \citep{forssell1999}. Short persistent records hold too few independent segments to separate a weak effect from a slow disturbance, and there the normal reference gives p values that are too small.
\citep{kiefer2005}. In such records the fold $t$ variant is safer when a false selection costs more than a missed one.
At $\phi=0.99$ the test found only \NpowPropPhiNNNA{} to \NpowPropPhiNNNB{} of the relevant variables, and the one-minute
SRU inputs were more persistent still (lag-one autocorrelation \NsruLagOneMin{} to \NsruLagOneMax{}). Such records need longer spans or independent operating periods, because coarser sampling of the same span adds no information. The $(p+1)K$ refits also grow with the number of tags; with hundreds of tags, process
units can be tested first as groups, with the fits run in parallel.

\section{Conclusions}\label{sec:conclusions}
This paper addressed the reliability of random-forest explanations when they are applied to plant records.
Autocorrelation and correlated inputs made standard explanations report relationships that the simulated plants did not
contain, while feedback hid one that they did.
Time-blocked refitting with an autocorrelation-robust test cut the false-discovery rate to
\NfdrPropAll{} averaged over the design cells, against \NfdrBaseMin{} to \NfdrBaseMax{} for standard methods, though persistent records exceeded
the nominal 0.05.
The contribution is a fit-test-draw procedure that pairs a predictive target with an autocorrelation-aware test and keeps
effect queries mostly inside the operating envelope.
For engineers, it replaces a ranking of every tag with tested selections and effects that state their limits.
Future work should restore the nominal rate and power on short persistent records and link interpretation to experiment
design, so that small set-point steps make plant records interpretable.

\FloatBarrier
\renewcommand{\bibfont}{\footnotesize}\setlength{\bibsep}{1pt plus 0.5pt}
\providecommand{\DOIprefix}{}\renewcommand{\DOIprefix}{}\def\doi#1.{}
\bibliographystyle{elsarticle-harv}
\bibliography{refs}

@article{kadlec2009,
  author = {Kadlec, Petr and Gabrys, Bogdan and Strandt, Sibylle},
  title = {{Data-driven Soft Sensors in the process industry}},
  year = {2009},
  journal = {Computers \& Chemical Engineering},
  volume = {33},
  number = {4},
  pages = {795--814},
  doi = {10.1016/j.compchemeng.2008.12.012}
}

@article{fortuna2005,
  author = {Fortuna, L. and Graziani, S. and Xibilia, M.G.},
  title = {{Soft sensors for product quality monitoring in debutanizer distillation columns}},
  year = {2005},
  journal = {Control Engineering Practice},
  volume = {13},
  number = {4},
  pages = {499--508},
  doi = {10.1016/j.conengprac.2004.04.013}
}

@article{fortuna2003,
  author = {Fortuna, L. and Rizzo, A. and Sinatra, M. and Xibilia, M.G.},
  title = {{Soft analyzers for a sulfur recovery unit}},
  year = {2003},
  journal = {Control Engineering Practice},
  volume = {11},
  number = {12},
  pages = {1491--1500},
  doi = {10.1016/s0967-0661(03)00079-0}
}

@article{breiman2001,
  author = {Breiman, Leo},
  title = {{Random Forests}},
  year = {2001},
  journal = {Machine Learning},
  volume = {45},
  number = {1},
  pages = {5--32},
  doi = {10.1023/a:1010933404324}
}

@article{friedman2001,
  author = {Friedman, Jerome H.},
  title = {{Greedy function approximation: A gradient boosting machine.}},
  year = {2001},
  journal = {The Annals of Statistics},
  volume = {29},
  number = {5},
  pages = {1189--1232},
  doi = {10.1214/aos/1013203451}
}

@article{apley2020,
  author = {Apley, Daniel W. and Zhu, Jingyu},
  title = {{Visualizing the Effects of Predictor Variables in Black Box Supervised Learning Models}},
  year = {2020},
  journal = {Journal of the Royal Statistical Society Series B: Statistical Methodology},
  volume = {82},
  number = {4},
  pages = {1059--1086},
  doi = {10.1111/rssb.12377}
}

@article{strobl2008,
  author = {Strobl, Carolin and Boulesteix, Anne-Laure and Kneib, Thomas and Augustin, Thomas and Zeileis, Achim},
  title = {{Conditional variable importance for random forests}},
  year = {2008},
  journal = {BMC Bioinformatics},
  volume = {9},
  number = {1},
  pages = {307},
  doi = {10.1186/1471-2105-9-307}
}

@article{lundberg2020,
  author = {Lundberg, Scott M. and Erion, Gabriel and Chen, Hugh and DeGrave, Alex and Prutkin, Jordan M. and Nair, Bala and Katz, Ronit and Himmelfarb, Jonathan and Bansal, Nisha and Lee, Su-In},
  title = {{From local explanations to global understanding with explainable AI for trees}},
  year = {2020},
  journal = {Nature Machine Intelligence},
  volume = {2},
  number = {1},
  pages = {56--67},
  doi = {10.1038/s42256-019-0138-9}
}

@article{hooker2021,
  author = {Hooker, Giles and Mentch, Lucas and Zhou, Siyu},
  title = {{Unrestricted permutation forces extrapolation: variable importance requires at least one more model, or there is no free variable importance}},
  year = {2021},
  journal = {Statistics and Computing},
  volume = {31},
  number = {6},
  pages = {82},
  doi = {10.1007/s11222-021-10057-z}
}

@article{molnar2023,
  author = {Molnar, Christoph and König, Gunnar and Bischl, Bernd and Casalicchio, Giuseppe},
  title = {{Model-agnostic feature importance and effects with dependent features: a conditional subgroup approach}},
  year = {2024},
  journal = {Data Mining and Knowledge Discovery},
  volume = {38},
  number = {5},
  pages = {2903--2941},
  doi = {10.1007/s10618-022-00901-9}
}

@article{lei2018,
  author = {Lei, Jing and G’Sell, Max and Rinaldo, Alessandro and Tibshirani, Ryan J. and Wasserman, Larry},
  title = {{Distribution-Free Predictive Inference for Regression}},
  year = {2018},
  journal = {Journal of the American Statistical Association},
  volume = {113},
  number = {523},
  pages = {1094--1111},
  doi = {10.1080/01621459.2017.1307116}
}

@article{williamson2021,
  author = {Williamson, Brian D. and Gilbert, Peter B. and Carone, Marco and Simon, Noah},
  title = {{Nonparametric variable importance assessment using machine learning techniques}},
  year = {2021},
  journal = {Biometrics},
  volume = {77},
  number = {1},
  pages = {9--22},
  doi = {10.1111/biom.13392}
}

@article{kursa2010,
  author = {Kursa, Miron B. and Rudnicki, Witold R.},
  title = {{Feature Selection with the Boruta Package}},
  year = {2010},
  journal = {Journal of Statistical Software},
  volume = {36},
  number = {11},
  pages = {1--13},
  doi = {10.18637/jss.v036.i11}
}

@article{auret2012,
  author = {Auret, Lidia and Aldrich, Chris},
  title = {{Interpretation of nonlinear relationships between process variables by use of random forests}},
  year = {2012},
  journal = {Minerals Engineering},
  volume = {35},
  pages = {27--42},
  doi = {10.1016/j.mineng.2012.05.008}
}

@article{aldrich2020,
  author = {Aldrich, Chris},
  title = {{Process Variable Importance Analysis by Use of Random Forests in a Shapley Regression Framework}},
  year = {2020},
  journal = {Minerals},
  volume = {10},
  number = {5},
  pages = {420},
  doi = {10.3390/min10050420}
}

@article{granger1974,
  author = {Granger, C.W.J. and Newbold, P.},
  title = {{Spurious regressions in econometrics}},
  year = {1974},
  journal = {Journal of Econometrics},
  volume = {2},
  number = {2},
  pages = {111--120},
  doi = {10.1016/0304-4076(74)90034-7}
}

@article{kunsch1989,
  author = {K{\"u}nsch, Hans R.},
  title = {{The Jackknife and the Bootstrap for General Stationary Observations}},
  year = {1989},
  journal = {The Annals of Statistics},
  volume = {17},
  number = {3},
  pages = {1217--1241},
  doi = {10.1214/aos/1176347265}
}

@article{newey1987,
  author = {Newey, Whitney K. and West, Kenneth D.},
  title = {{A Simple, Positive Semi-Definite, Heteroskedasticity and Autocorrelation Consistent Covariance Matrix}},
  year = {1987},
  journal = {Econometrica},
  volume = {55},
  number = {3},
  pages = {703--708},
  doi = {10.2307/1913610}
}

@article{andrews1991,
  author = {Andrews, Donald W. K.},
  title = {{Heteroskedasticity and Autocorrelation Consistent Covariance Matrix Estimation}},
  year = {1991},
  journal = {Econometrica},
  volume = {59},
  number = {3},
  pages = {817--858},
  doi = {10.2307/2938229}
}

@article{roberts2017,
  author = {Roberts, David R. and Bahn, Volker and Ciuti, Simone and Boyce, Mark S. and Elith, Jane and Guillera‐Arroita, Gurutzeta and Hauenstein, Severin and Lahoz‐Monfort, José J. and Schröder, Boris and Thuiller, Wilfried and Warton, David I. and Wintle, Brendan A. and Hartig, Florian and Dormann, Carsten F.},
  title = {{Cross‐validation strategies for data with temporal, spatial, hierarchical, or phylogenetic structure}},
  year = {2017},
  journal = {Ecography},
  volume = {40},
  number = {8},
  pages = {913--929},
  doi = {10.1111/ecog.02881}
}

@article{benjamini1995,
  author = {Benjamini, Yoav and Hochberg, Yosef},
  title = {{Controlling the False Discovery Rate: A Practical and Powerful Approach to Multiple Testing}},
  year = {1995},
  journal = {Journal of the Royal Statistical Society Series B: Statistical Methodology},
  volume = {57},
  number = {1},
  pages = {289--300},
  doi = {10.1111/j.2517-6161.1995.tb02031.x}
}

@article{forssell1999,
  author = {Forssell, Urban and Ljung, Lennart},
  title = {{Closed-loop identification revisited}},
  year = {1999},
  journal = {Automatica},
  volume = {35},
  number = {7},
  pages = {1215--1241},
  doi = {10.1016/s0005-1098(99)00022-9}
}

@article{uppal1974,
  author = {Uppal, A. and Ray, W.H. and Poore, A.B.},
  title = {{On the dynamic behavior of continuous stirred tank reactors}},
  year = {1974},
  journal = {Chemical Engineering Science},
  volume = {29},
  number = {4},
  pages = {967--985},
  doi = {10.1016/0009-2509(74)80089-8}
}

@article{wang2015,
  author = {Wang, Fan and Tan, Shuai and Shi, Hongbo},
  title = {{Hidden Markov model-based approach for multimode process monitoring}},
  year = {2015},
  journal = {Chemometrics and Intelligent Laboratory Systems},
  volume = {148},
  pages = {51--59},
  doi = {10.1016/j.chemolab.2015.08.025}
}

@book{fortuna2007,
  author = {Fortuna, Luigi and Graziani, Salvatore and Rizzo, Alessandro and Xibilia, Maria Gabriella},
  title = {{Soft Sensors for Monitoring and Control of Industrial Processes}},
  year = {2007},
  publisher = {Springer London},
  series = {Advances in Industrial Control},
  doi = {10.1007/978-1-84628-480-9}
}

@article{racine2000,
  author = {Racine, Jeff},
  title = {{Consistent cross-validatory model-selection for dependent data: hv-block cross-validation}},
  year = {2000},
  journal = {Journal of Econometrics},
  volume = {99},
  number = {1},
  pages = {39--61},
  doi = {10.1016/s0304-4076(00)00030-0}
}

@article{altmann2010,
  author = {Altmann, Andr{\'e} and Tolo{\c{s}}i, Laura and Sander, Oliver and Lengauer, Thomas},
  title = {{Permutation importance: a corrected feature importance measure}},
  year = {2010},
  journal = {Bioinformatics},
  volume = {26},
  number = {10},
  pages = {1340--1347},
  doi = {10.1093/bioinformatics/btq134}
}

@article{candes2018,
  author = {Cand{\`e}s, Emmanuel and Fan, Yingying and Janson, Lucas and Lv, Jinchi},
  title = {{Panning for gold: `model-X' knockoffs for high dimensional controlled variable selection}},
  year = {2018},
  journal = {Journal of the Royal Statistical Society Series B: Statistical Methodology},
  volume = {80},
  number = {3},
  pages = {551--577},
  doi = {10.1111/rssb.12265}
}

@inproceedings{dai2016,
  author = {Dai, Ran and Barber, Rina},
  title = {{The knockoff filter for FDR control in group-sparse and multitask regression}},
  year = {2016},
  booktitle = {Proceedings of the 33rd International Conference on Machine Learning},
  series = {Proceedings of Machine Learning Research},
  volume = {48},
  pages = {1851--1859}
}

@article{mentch2016,
  author = {Mentch, Lucas and Hooker, Giles},
  title = {{Quantifying uncertainty in random forests via confidence intervals and hypothesis tests}},
  year = {2016},
  journal = {Journal of Machine Learning Research},
  volume = {17},
  number = {26},
  pages = {1--41}
}

@article{kiefer2005,
  author = {Kiefer, Nicholas M. and Vogelsang, Timothy J.},
  title = {{A new asymptotic theory for heteroskedasticity-autocorrelation robust tests}},
  year = {2005},
  journal = {Econometric Theory},
  volume = {21},
  number = {6},
  pages = {1130--1164},
  doi = {10.1017/s0266466605050565}
}
\end{document}